\documentclass[10pt,twocolumn,letterpaper]{article}

\usepackage{cvpr}              

\usepackage{microtype}

\usepackage{mathtools}
\usepackage{algorithm}
\usepackage{algpseudocode}
\usepackage{tikz}
\usepackage{colortbl}
\definecolor{tabfirst}{HTML}{F9DDD8}
\definecolor{tabnext}{HTML}{DFEDF6}
\newcommand{\tabbest}[1]{\cellcolor{tabfirst}\textbf{#1}}
\newcommand{\tabsecond}[1]{\cellcolor{tabnext}#1}
\usetikzlibrary{arrows.meta,positioning,calc}
\newcommand{\method}{TrajLite-Fuse}
\newcommand{\IR}{\mathrm{ir}}
\newcommand{\VI}{\mathrm{vi}}

\newcommand{\scene}{\mathrm{scene}}
\newcommand{\obj}{\mathrm{obj}}
\newcommand{\clip}{\operatorname{clip}}
\newcommand{\norm}{\operatorname{Normalize}}
\newcommand{\ROI}{\operatorname{ROI}}
\newcommand{\Warp}{\operatorname{Warp}}
\newcommand{\sg}{\operatorname{stopgrad}}
\newcommand{\TopB}{\operatorname{TopB}}
\newcommand{\Active}{\textsc{Active}}
\newcommand{\Dormant}{\textsc{Dormant}}
\newcommand{\Terminated}{\textsc{Terminated}}

\definecolor{cvprblue}{rgb}{0.21,0.49,0.74}
\usepackage[breaklinks,colorlinks,allcolors=cvprblue]{hyperref}

\def\confName{CVPR}
\def\confYear{2027}

\title{Keeping Targets on Track: Evidence-Grounded Lightweight\\Infrared--Visible Video Fusion}

\author{
Chusheng Fang\textsuperscript{1}, Xilai Li\textsuperscript{2}, Hang Liu\textsuperscript{1},
Haishu Tan\textsuperscript{1}, Huafeng Li\textsuperscript{3}, Xiaosong Li\textsuperscript{1,$*$}\\[3pt]
{\small\textsuperscript{1}Foshan University}\\
{\small\textsuperscript{2}The Hong Kong University of Science and Technology (Guangzhou)}\\
{\small\textsuperscript{3}Kunming University of Science and Technology}
}

\begin{document}

\maketitle
{\let\thefootnote\relax\footnotetext{\parbox{\dimexpr\linewidth-15pt\relax}{\raggedright
\textsuperscript{$*$}Corresponding author:
\texttt{lixiaosong@buaa.edu.cn}}}}

\begin{abstract}
Infrared--visible video fusion aims to preserve recognizable target cues under changing illumination and partial occlusion. Yet, frame-level quality and scene-level temporal consistency are insufficient to ensure target continuity across frames. To address this gap, we propose TrajLite-Fuse, a causal framework that makes persistent target identity an explicit control signal for current-frame fusion. A motion-aligned scene branch produces a complete base frame, while a fixed-capacity trajectory bank maintains target geometry, identity, and lifecycle state for selective refinement. Within a shared refinement budget, selected active trajectories guide the mixing and transformation of current infrared, visible, and scene-enhanced features according to persistent identity. Lifecycle gates modulate the writeback weights of active trajectories, while normalized track-to-pixel composition combines their spatially supported residuals with the base frame through pixel-wise normalization. The resulting image integrates targeted corrections with complete scene coverage, and compact scene and trajectory states support streaming inference. Experiments on multiple datasets demonstrate improved fusion quality and temporal consistency. Gains in downstream tracking further highlight the value of identity-guided image formation in preserving recognizable target cues across frames.

\ \textup{Code:}~\href{https://github.com/fcsss/TrajLite-Fuse}%
{\texttt{github.com/fcsss/TrajLite-Fuse}}
\end{abstract}

\begin{figure}[t]
\centering
\includegraphics[width=\columnwidth,pagebox=cropbox,clip]{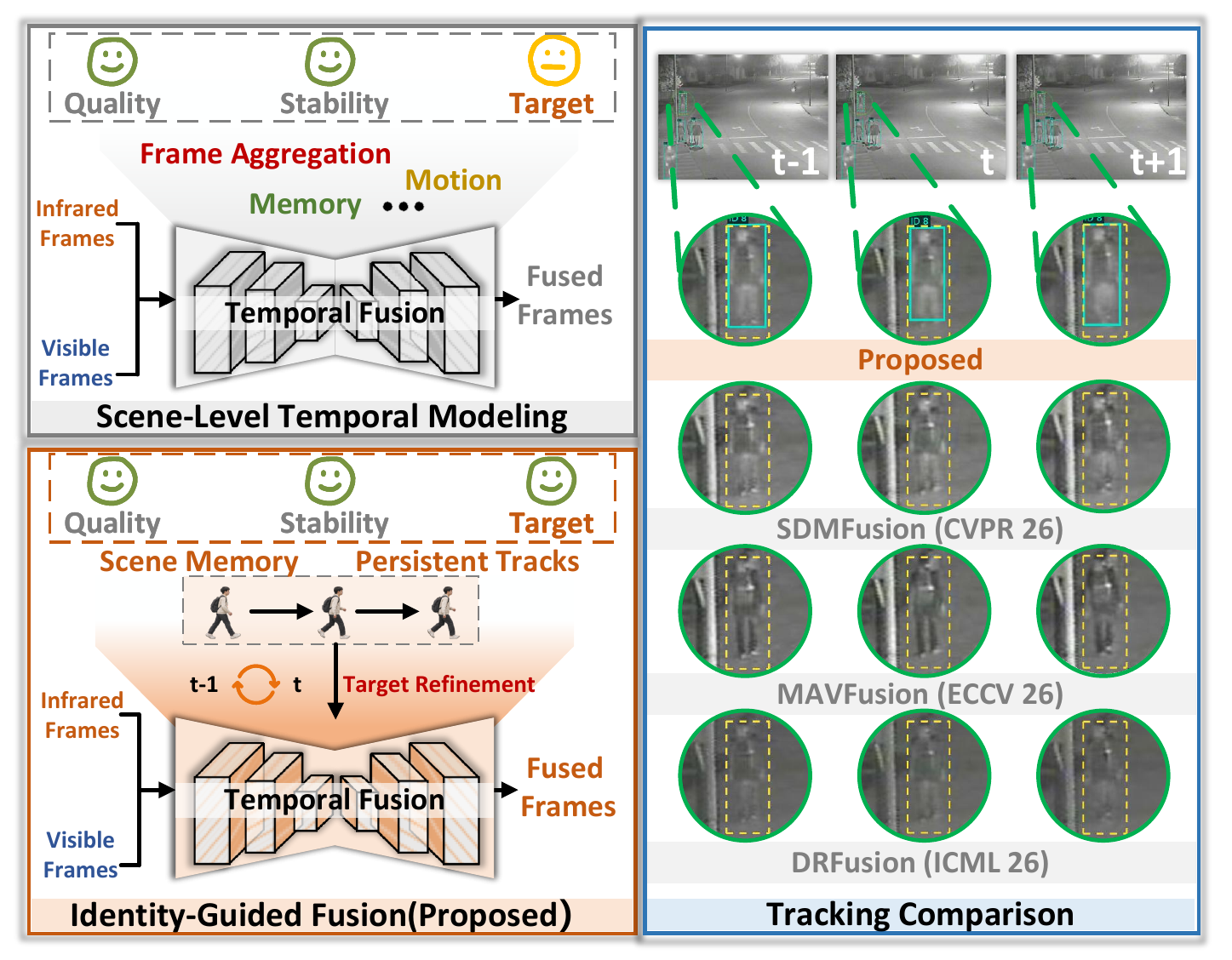}
\caption{Trajectory-guided fusion (left) and visual comparisons of target continuity across frames (right).}
\label{fig:motivation}
\end{figure}

\section{Introduction}
\label{sec:intro}

A pedestrian moving from a sunlit street into shadow presents changing visible texture and thermal contrast, and partial occlusion changes the observations available for fusion. Across these changes, the pedestrian remains the same target. A useful fused video therefore preserves salient details in individual frames and retains the observable cues that allow a target to be recognized and followed over time. This continuity supports continuous perception by maintaining the relation between target appearance and identity across frames. Preserving outlines and contrast throughout the sequence supplies visual evidence for association and connects image quality with downstream video analysis.

Infrared--visible image fusion has progressed from complementary feature reconstruction to task-aware preservation of salient content~\citep{zhao2023cddfuse,liu2022tardal,yang2026customized}. Video fusion further exploits temporal interaction, motion information, and consistency to improve successive outputs~\citep{gong2025temcoco,tang2026videofusion,liu2026streaming}. These advances strengthen image quality and scene coherence, establishing a foundation for preserving individual targets across time. Temporal aggregation aligns scene content, and detection-oriented guidance emphasizes target appearance. Persistent identity supplies an additional reference for linking successive observations and guiding how each target contributes to later fused frames. As illustrated in Fig.~\ref{fig:motivation}, this connects remembering \emph{which target persists} with deciding \emph{how current observations of that target should form the fused image}. The research question is how temporal information about persistent targets guides fusion across changing observations.

We use persistent identity to guide the integration of current visual evidence. During partial occlusion, trajectory state provides an association reference, and current observations describe the visible target structure and position. Connecting this state to fused pixels gives trajectory learning a direct role in image formation. We distinguish three roles in this process. Persistent trajectory states identify and localize targets across time, current infrared and visible features provide the content for image refinement, and lifecycle-aware control determines the contribution from each trajectory. Historical identity thus shapes the fusion decision through feature mixing and transformation, while local corrections read the current source features and base representation. A separate scene path provides complete image coverage throughout the sequence and supplies the background context for local target refinement.

We implement this principle in \method{}, a causal architecture combining motion-aligned scene memory with a compact, fixed-capacity trajectory bank. The scene branch generates a complete base frame while attenuating historical influence in predicted target regions. The bank updates geometry, identity, and lifecycle state from current observations and allocates a fixed refinement budget to active trajectories. Each selected identity conditions a shared local refiner operating on current infrared, visible, and base features, translating persistent identity into a spatially supported image correction. Lifecycle gates assign writeback weights to active tracks, while normalized Track-to-Pixel composition integrates local residuals and scales their combined effect where targets overlap. The base frame supplies the surrounding scene context. This design links persistent target identity to fused pixels while retaining complete scene coverage through compact scene memory and a trajectory bank whose storage scales with resolution and capacity.

Our main contributions are summarized as follows:
\begin{itemize}
\item We introduce a target-centered view of temporal fusion and a causal dual-memory framework that connects persistent trajectory identity with full-scene image formation.
\item We develop identity-conditioned, lifecycle-gated refinement that uses current multimodal observations and allocates computation to active targets within a fixed budget.
\item We introduce normalized Track-to-Pixel composition with spatially supported corrections, complete base coverage, and lifecycle gates for active target updates.
\end{itemize}

\begin{figure*}[t]
\centering
\includegraphics[width=\textwidth,pagebox=cropbox,clip]{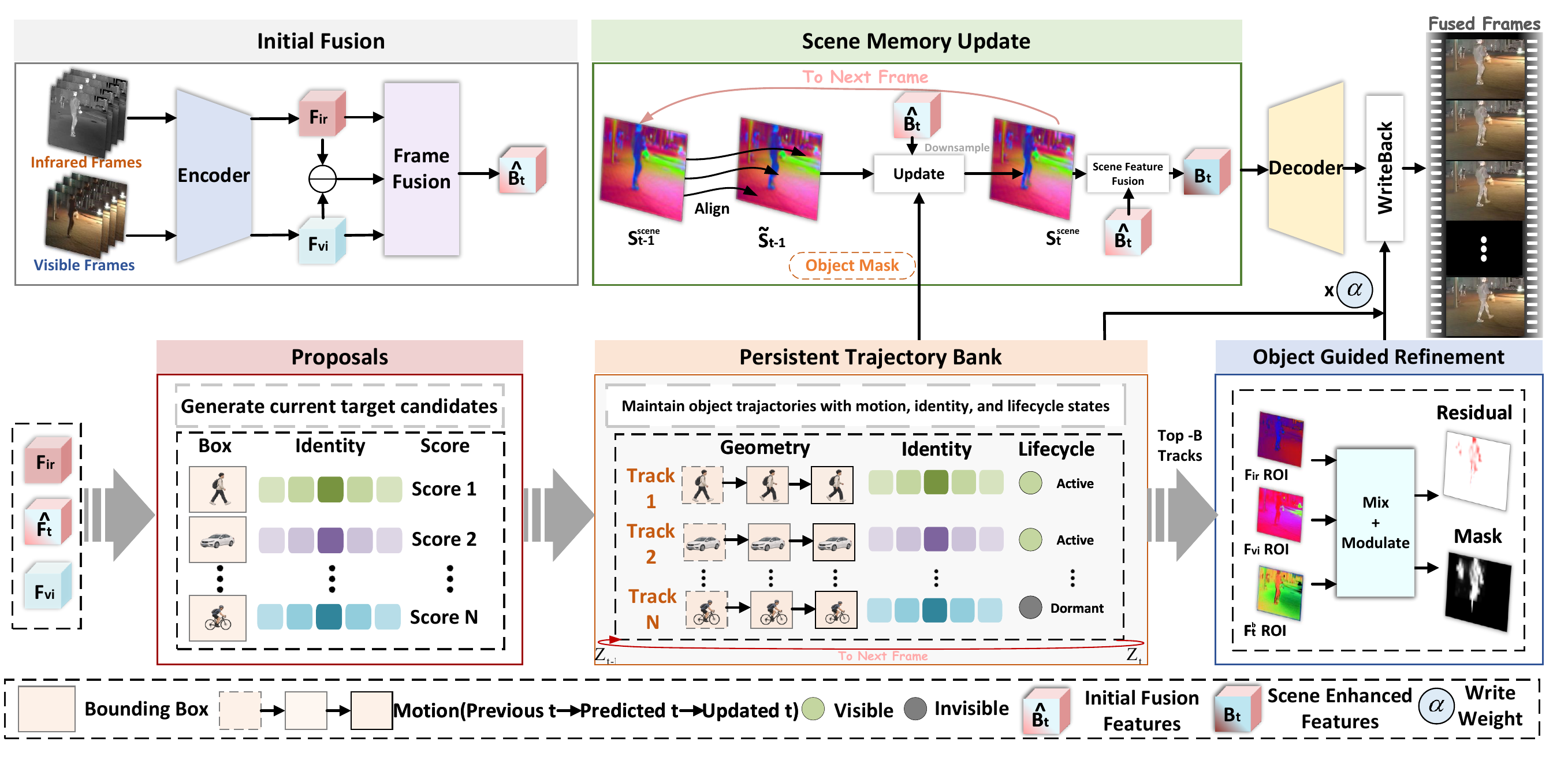}
\caption{Overview of \method. Scene memory generates a complete base frame; persistent trajectories guide identity-conditioned refinement of current features and lifecycle-gated, normalized writeback.}
\label{fig:overview}
\end{figure*}

\section{Related Work}
\label{sec:related}

\paragraph{Spatial and task-aware image fusion.}
CDDFuse~\citep{zhao2023cddfuse} models shared and complementary features, while RegionFuse~\citep{xia2026regionfuse} adapts fusion to regional image statistics. UMCFuse~\citep{li2025umcfuse} uses decomposition and adaptive denoising for complex scenes, and AWFusion~\citep{li2026awfusion} integrates restoration with fusion under adverse weather conditions. For task-oriented fusion, TarDAL~\citep{liu2022tardal} incorporates detection-aware adversarial learning, TDFusion~\citep{bai2025tdfusion} learns fusion losses, and DCEvo~\citep{liu2025dcevo} coordinates fusion and perception through evolutionary optimization. CDTFusion~\citep{zhao2026cdtfusion} combines cross-domain adaptation with task interaction, Customized Fusion~\citep{yang2026customized} uses task feedback, and EVAFusion~\citep{liu2026evafusion} introduces optimization guided by human feedback. These methods emphasize spatial information preservation, robustness, and perception-oriented fusion.

\paragraph{Temporal and efficient video fusion.}
TemCoCo~\citep{gong2025temcoco} combines temporal visual and semantic cues, while VideoFusion~\citep{tang2026videofusion} models spatio-temporal interaction. SDMFusion~\citep{liu2026streaming} uses memory-augmented streaming diffusion, and DRFusion~\citep{li2026drfusion} stabilizes history-conditioned generation. DRT-VF~\citep{du2026drtvf} combines one-step diffusion with temporal consistency and motion compensation, while V2VFusion~\citep{chen2026v2vfusion} employs text-controlled video diffusion for degradation-aware fusion. MAVFusion~\citep{li2026mavfusion} improves efficiency by allocating sparse cross-modal interaction to motion-defined regions. These approaches advance temporal feature integration, generative consistency, and motion-aware computation.

\paragraph{Tracking and trajectory-guided representations.}
TrackFormer~\citep{meinhardt2022trackformer} propagates track queries, MOTIP~\citep{gao2025motip} predicts identities from trajectory context, and HAT~\citep{gao2026hat} adapts ReID features using historical tracks. Tracktention~\citep{lai2025tracktention} uses point trajectories to align video features, while FiLM~\citep{perez2018film} provides a general mechanism for feature conditioning. The tracking and trajectory-based methods support identity association or trajectory-guided feature interaction. Building on these roles, \method{} conditions fusion of current observations on persistent target identity and uses lifecycle state to control how each trajectory contributes to the fused pixels.

\section{Method}
\label{sec:method}

\subsection{Causal formulation and design}
We consider temporally synchronized, spatially registered infrared and visible luminance frames $I_t,V_t\in[0,1]^{H\times W}$. As shown in Fig.~\ref{fig:overview}, \method{} produces a fused frame $Y_t$ and updates its causal state:
\begin{equation}
 (Y_t,S_t)=\mathcal{F}(I_t,V_t;S_{t-1}),\qquad
 S_t=(S_t^{\scene},\mathcal{Z}_t).
\end{equation}
The low-resolution scene state $S_t^{\scene}$ maintains dense temporal context, while the $K$-slot trajectory bank $\mathcal{Z}_t$ maintains persistent target identity, geometry, and lifecycle. Scene memory captures spatial evolution, whereas trajectory memory links observations of the same target over time. Updated trajectories identify regions for attenuating scene history and refining current observations. The scene branch produces a complete base frame $Y_t^0$; selected tracks then guide local corrections. Trajectory updates precede scene fusion and refinement, preserving causality.

\paragraph{Current-frame features.}
Modality-specific shallow stems and embeddings feed a shared backbone built from depthwise and pointwise convolutions. For $m\in\{\IR,\VI\}$, $F^1_{m,t}$ and $F^2_{m,t}$ denote half- and quarter-resolution features. The quarter-resolution features are fused as
\begin{equation}
 \widehat B_t=f_b\!\left([F_{\IR,t}^{2},F_{\VI,t}^{2},
 |F_{\IR,t}^{2}-F_{\VI,t}^{2}|]\right).
 \label{eq:temporary}
\end{equation}
This representation supports both target proposals and dense scene fusion.

\subsection{Persistent trajectory bank}
\label{sec:bank}
Each occupied slot contains $z_{k,t}=(g_{k,t},a_{k,t},\ell_{k,t})$, comprising a normalized box and motion $g_{k,t}$, a normalized identity embedding $a_{k,t}$, and lifecycle state $\ell_{k,t}$. It stores existence and visibility probabilities $p^e_{k,t}$ and $p^v_{k,t}$, observation confidence $q_{k,t}$, status, and bookkeeping counters.

\paragraph{Observation-guided state update.}
A lightweight head predicts objectness, boxes, and identity embeddings from $F^2_{\IR,t}$, $F^2_{\VI,t}$, and $\widehat B_t$; uncovered proposal peaks initialize available slots. For an existing track, a motion predictor estimates $\bar b_{k,t}$. Sampling points with learned offsets around this box gather paired observations $o_{k,t}^{\IR}$ and $o_{k,t}^{\VI}$, which yield lifecycle estimates and a geometry correction:
\begin{equation}
 b_{k,t}=\Pi_{\mathcal B}\!\left(\bar b_{k,t}
       +p^v_{k,t}\,\delta b_{k,t}\right).
 \label{eq:geometry}
\end{equation}
Here $\Pi_{\mathcal B}$ enforces valid normalized boxes, and motion is updated from consecutive boxes. The paired observations also yield an identity candidate $\widehat a_{k,t}$, which updates the persistent identity as
\begin{align}
 u_{k,t}&=p^e_{k,t}p^v_{k,t}q_{k,t},\\
 a_{k,t}&=\norm\!\left((1-u_{k,t})a_{k,t-1}
                         +u_{k,t}\widehat a_{k,t}\right).
 \label{eq:identity}
\end{align}
Thus, observation confidence regulates how strongly current appearance updates the persistent identity. Compact geometry, identity, and lifecycle states pass across frames.

\paragraph{Lifecycle and selective allocation.}
An \Active{} track guides image refinement; a \Dormant{} track retains identity and motion for reactivation; a \Terminated{} slot is released after prolonged absence or expiration of the dormant lifetime. Dormant tracks are periodically matched one-to-one with current proposals using identity similarity, geometric reachability, and objectness. The lifecycle-dependent writeback gate is
\begin{equation}
 \alpha_{k,t}=\mathbf{1}[\ell_{k,t}=\Active]\,
                    p^e_{k,t}p^v_{k,t}q_{k,t}.
 \label{eq:alpha}
\end{equation}
This gate gives active tracks an image contribution weighted by existence, visibility, and observation confidence, following the trajectory lifecycle.

Coarse support masks $\bar M_{k,t}$ are predicted from track geometry and confidence conditioned on current features and persistent identity. Active tracks are ranked by
\begin{equation}
 s_{k,t}=\alpha_{k,t}
 \left(d^{\mathrm{cross}}_{k,t}+d^{\mathrm{id}}_{k,t}
 +d^{\mathrm{motion}}_{k,t}+d^{\mathrm{mask}}_{k,t}+q_{k,t}\right).
 \label{eq:score}
\end{equation}
The first four terms measure mean absolute cross-modal feature disagreement, cosine identity distance, motion magnitude, and coarse-mask ambiguity, respectively; $d^{\mathrm{mask}}_{k,t}=4\bar m_{k,t}(1-\bar m_{k,t})$ for mean mask value $\bar m_{k,t}$. A budget of $B$ regions serves positive-score active tracks, $\mathcal R_t=\TopB(s_t)$. By default, $K=16$ and $B=4$. The bank allocates local fusion computation to selected persistent targets.

\subsection{Motion-aligned scene base}
\label{sec:scene}
The scene branch preserves complete coverage and regulates history using trajectory support. Downsampling $\widehat B_t$ gives the one-eighth-resolution feature $\widehat S_t$. A lightweight offset head aligns the previous scene state:
\begin{equation}
 D_t=f_D([S_{t-1}^{\scene},\widehat S_t]),\qquad
 \widetilde S_{t-1}=\Warp(S_{t-1}^{\scene},D_t).
\end{equation}
The displacement field uses normalized sampling coordinates and is resized for image-level warping. Alignment confidence $C_t\in[0,1]$ is predicted from current and aligned features and their difference. The updated tracks define a coarse target union,
\begin{equation}
 M_t^{\obj}=\clip\!\left(
 \sum_k\mathbf{1}[\ell_{k,t}=\Active]p^v_{k,t}\bar M_{k,t},0,1\right).
\end{equation}
All active tracks contribute to the scene-level object union, and Top-$B$ selection allocates local refinement.
After resizing $M_t^{\obj}$ to scene scale, we update with $m_t=(1-M_t^{\obj})C_t$ and a learned channel gate $G_t\in[0,1]$:
\begin{equation}
 S_t^{\scene}=\widehat S_t+
 m_t(1-G_t)\odot(\widetilde S_{t-1}-\widehat S_t).
 \label{eq:scene}
\end{equation}
This update blends aligned history and current features according to alignment confidence and the coarse support of active targets. Trajectory state influences image formation through coarse support for scene-history reuse and identity conditioning for local correction. This preserves dense base context while reserving target-specific decisions for the refiner. The scene feature $B_t=f_s([\widehat B_t,\operatorname{Up}(S_t^{\scene})])$ feeds a decoder generating $Y_t^0\in[0,1]$ from $B_t$, shallow features, and current sources. Cold starts and detected scene changes reset both states, initializing the scene from $\widehat S_t$.

\subsection{Identity-conditioned local refinement}
\label{sec:refiner}
For each $k\in\mathcal R_t$, we sample current infrared, visible, and scene-enhanced features at the updated box:
\begin{align}
 L^m_{k,t}&=\ROI(F^2_{m,t},b_{k,t}),\quad m\in\{\IR,\VI\},\nonumber\\
 L^b_{k,t}&=\ROI(B_t,b_{k,t}).
\end{align}
Batched bilinear sampling produces fixed-size regions. Pooled region features and persistent identity determine softmax mixing weights $\pi_{k,t}^{\IR}$, $\pi_{k,t}^{\VI}$, and $\pi_{k,t}^{b}$:
\begin{equation}
 C_{k,t}=\pi_{k,t}^{\IR}L^\IR_{k,t}
       +\pi_{k,t}^{\VI}L^\VI_{k,t}
       +\pi_{k,t}^{b}L^b_{k,t}.
\end{equation}
The weights mix complementary content under identity guidance. A shared block forms $H_{k,t}=h(C_{k,t})$, followed by identity-conditioned FiLM~\citep{perez2018film} and low-rank modulation:
\begin{equation}
 \widetilde H_{k,t}=(1+\gamma_{k,t})\odot H_{k,t}+\beta_{k,t}
 +U\!\left(s_{k,t}^{\mathrm{lr}}\odot V C_{k,t}\right).
 \label{eq:film}
\end{equation}
Modulation coefficients $\gamma_{k,t}$, $\beta_{k,t}$, and $s_{k,t}^{\mathrm{lr}}$ are generated from $a_{k,t}$; $U,V$ are shared pointwise projections through a low-dimensional space. Thus, persistent identity conditions a shared refiner operating on current source features and the updated scene representation. The same target guides different mixtures and transformations as infrared and visible cues vary in usefulness. Shared refinement and trajectory selection allocate a fixed computation budget to identity-conditioned processing.

Two heads predict the spatial support mask and the associated luminance correction:
\begin{align}
 M^{\mathrm{roi}}_{k,t}
 &=\sigma\!\left(h_M([\widetilde H_{k,t},C_{k,t},\bar M^{\mathrm{roi}}_{k,t}])\right),\\
 r^{\mathrm{roi}}_{k,t}
 &=\delta_{\max}\tanh\!\left(h_r([\widetilde H_{k,t},L^b_{k,t}])\right).
 \label{eq:residual}
\end{align}
Bilinear placement maps them to image-space $M_{k,t}$ and $r_{k,t}$, with spatial support given by the corresponding ROI. Defaults are $12\times12$ regions and $\delta_{\max}=0.06$.

\subsection{Normalized Track-to-Pixel composition}
\label{sec:composition}
Trajectory identity shapes each local correction; lifecycle and spatial support determine how it enters the fused frame. Let $w_{k,t}(x)=\alpha_{k,t}M_{k,t}(x)\geq0$. Writeback is
\begin{align}
 \omega_{k,t}(x)&=\frac{w_{k,t}(x)}{1+\sum_{j\in\mathcal R_t}w_{j,t}(x)},\label{eq:weights}\\
 Y_t(x)&=\clip\!\left(Y_t^0(x)+
 \sum_{k\in\mathcal R_t}\omega_{k,t}(x)r_{k,t}(x),0,1\right).
 \label{eq:output}
\end{align}
Let $W_t(x)=\sum_{k\in\mathcal R_t}w_{k,t}(x)$. Before clipping, normalization assigns weight $1/(1+W_t)$ to the base and distributes the remaining weight across locally corrected candidates. This normalization combines overlapping targets while preserving the base when $W_t(x)=0$. The lifecycle gate and predicted mask jointly weight each trajectory at every pixel, linking predicted track activity with the spatial extent and strength of its correction.

The residual scale and normalized weights give
\begin{equation}
 |Y_t(x)-Y_t^0(x)|
 \leq\delta_{\max}\frac{W_t(x)}{1+W_t(x)}
 <\delta_{\max}.
 \label{eq:bound}
\end{equation}
The base range $Y_t^0\in[0,1]$ makes this relationship hold through clipping. Together with Eq.~\eqref{eq:alpha}, the compositor integrates spatially supported target updates, maintains complete base coverage, and assigns active trajectories a confidence-weighted contribution. The inverse color transform combines fused luminance and visible chrominance for color output.

\subsection{Streaming computation}
The scene tensor and $K$ compact trajectories require persistent storage
\begin{equation}
 O\!\left(C_s\frac{HW}{64}+Kd\right),
\end{equation}
where $C_s$ is the scene channel count and $d$ the track-state dimension. Each step allocates $K$ trajectory slots and a budget of $B$ refinement regions. Temporary image-space canvases use $O(BHW)$ memory and are released after each frame. Image resolution determines the cost of proposal discovery and base-frame decoding, and the target budget determines local refinement work. Historical storage scales with spatial resolution and bank capacity. Inference passes detached scene and trajectory states between successive frames.

\begin{algorithm}[t]
\caption{Causal inference with \method}
\label{alg:stream}
\begin{algorithmic}[1]
\Require Paired frame $(I_t,V_t)$, previous state $S_{t-1}$
\State Encode current features and construct $\widehat B_t,\widehat S_t$
\State Reset previous state if a scene change is detected
\State Propose targets; update, reactivate, and initialize tracks
\State Form coarse target masks and select active Top-$B$
\State Align scene history and decode the base frame $Y_t^0$
\State Extract selected ROIs; predict identity-conditioned masks and residuals
\State Compose $Y_t$ using Eqs.~\eqref{eq:weights}--\eqref{eq:output}
\State \Return $Y_t$ and detached $(S_t^{\scene},\mathcal Z_t)$
\end{algorithmic}
\end{algorithm}

\section{Training}
\label{sec:training}
Paired infrared and visible frames provide the source references for fusion supervision. Boxes, identities, and visibility supervise trajectory learning.

\subsection{Image and trajectory objectives}
\paragraph{Full-scene fusion.}
For predicted luminance $P$, we match source intensities, gradients, and structure:
\begin{align}
 \mathcal L_{\mathrm{fus}}(P)
 &=\lambda_i\langle|P-\max(I_t,V_t)|\rangle\nonumber\\
 &\quad+\lambda_g\langle|\nabla P-\max(\nabla I_t,\nabla V_t)|\rangle\nonumber\\
 &\quad+\frac{\lambda_s}{2}
 \left(\mathcal L_{\mathrm{ssim}}(P,I_t)+\mathcal L_{\mathrm{ssim}}(P,V_t)\right),
 \label{eq:fusionloss}
\end{align}
Here $\nabla$ gives gradient magnitude and $\langle\cdot\rangle$ the spatial mean.

We align the previous base frame, $\widetilde Y^0_{t-1}=\Warp(Y^0_{t-1},D_t)$, to supervise temporal alignment:
\begin{equation}
 \mathcal L_{\mathrm{temp}}=
 \frac{\sum_x\sg(\mu_t(x))
 |Y_t^0(x)-\widetilde Y^0_{t-1}(x)|}
 {\max(1,\sum_x\sg(\mu_t(x)))}.
 \label{eq:temploss}
\end{equation}
The weight $\mu_t=m_t$ from Eq.~\eqref{eq:scene} weights reliably aligned background regions. Applying $\sg$ holds the weighting fixed during gradient computation.

\paragraph{Trajectory learning.}
We train the bank with
\begin{align}
 \mathcal L_{\mathrm{track}}={}&
 \lambda_o\mathcal L_{\mathrm{obj}}+
 \lambda_b\mathcal L_{\mathrm{box}}+
 \lambda_c\mathcal L_{\mathrm{coarse}}\nonumber\\
 &+\lambda_a\mathcal L_{\mathrm{id}}+
 \lambda_l\mathcal L_{\mathrm{life}}+
 \lambda_r\mathcal L_{\mathrm{react}}.
\end{align}
Objectness uses focal loss, and boxes use $\ell_1$ and generalized IoU losses. Box annotations supervise both mask heads through binary cross-entropy and Dice losses. Coarse masks use soft targets. A supervised contrastive loss links identities across frames. Binary losses supervise existence, visibility, and reactivation.

\paragraph{Local correction.}
We supervise $Y_t$ over the full frame and annotated target regions ($\mathcal L_{\mathrm{obj\text{-}fus}}$). With writable support $U_t=\clip(\sum_{k\in\mathcal R_t}\alpha_{k,t}M_{k,t},0,1)$, we weight base-frame deviations by $1-U_t$ and residual magnitudes by $M_{k,t}$:
\begin{align}
 \mathcal L_{\mathrm{bg}}&=
 \left\langle(1-U_t)|Y_t-Y_t^0|\right\rangle,\\
 \mathcal L_{\mathrm{res}}&=
 \frac{\sum_{k,x}M_{k,t}(x)|r_{k,t}(x)|}
 {\max(1,\sum_{k,x}M_{k,t}(x))},
\end{align}
The refinement objective includes fine-mask supervision $\mathcal L_{\mathrm{fine}}$ and mask total variation $\mathcal L_{\mathrm{tv}}$:
\begin{align}
 \mathcal L_{\mathrm{ref}}={}&\mathcal L_{\mathrm{fus}}(Y_t)
 +\lambda_{of}\mathcal L_{\mathrm{obj\text{-}fus}}
 +\lambda_f\mathcal L_{\mathrm{fine}}\nonumber\\
 &+\lambda_{bg}\mathcal L_{\mathrm{bg}}
 +\lambda_{res}\mathcal L_{\mathrm{res}}
 +\lambda_{tv}\mathcal L_{\mathrm{tv}}.
\end{align}

\subsection{Four-stage optimization}
\paragraph{Stage 1: scene base.}
Scene-base training updates the encoder, scene branch, and base decoder using $\mathcal L_{\mathrm{fus}}(Y_t^0)+\lambda_t\mathcal L_{\mathrm{temp}}$.

\paragraph{Stage 2: persistent trajectories.}
The proposal head and bank minimize $\mathcal L_{\mathrm{track}}$ with a frozen base branch and a lower encoder learning rate. We carry state across three consecutive eight-frame chunks, detaching gradients between chunks. We augment clips with occlusion, observation dropout, modality degradation, box perturbations, camera motion, and boundary exits.

\paragraph{Stage 3: identity-conditioned refinement.}
The refiner, encoder, and bank minimize $\mathcal L_{\mathrm{ref}}$ with the base feature builder, scene branch, and decoder frozen. Once per clip, we sample perturbed ground-truth or predicted trajectories for conditioning. Ground-truth probabilities are $0.8$, $0.5$, and $0.2$ over successive $30\%$, $40\%$, and $30\%$ intervals. Conditioning receives the perturbations.

\paragraph{Stage 4: joint optimization.}
We mix fusion and annotated tracking batches at $2{:}1$. Fusion batches optimize image fusion and scene temporal consistency. Tracking batches minimize $\mathcal L_{\mathrm{ref}}+\mathcal L_{\mathrm{track}}+\lambda_t\mathcal L_{\mathrm{temp}}$. Inference uses proposals and trajectories predicted from current inputs.

\section{Experiments}
\label{sec:experiments}

\subsection{Experimental setup}
\paragraph{Data and implementation.}
We train the fusion branch on 39 registered infrared--visible video sequences (27,612 frame pairs) and use 70 sequences (46,018 frame pairs) with bounding boxes and identities for trajectory learning, splitting train and test by original sequence. We evaluate fusion on 20 sequences each from HDO~\citep{xie2024rcvs}, M3SVD~\citep{tang2026videofusion}, and VT-MOT~\citep{zhu2025vtmot}. We train at $384\times512$ resolution using AdamW~\citep{loshchilov2019adamw}, mixed precision, and an exponential moving average of model weights. At inference, \method{} processes frames causally with $K=16$ trajectory slots, a refinement budget of $B=4$, and a residual bound of $0.06$.

\paragraph{Comparison methods.}
Four video methods cover motion-aware sparse interaction (MAVFusion~\citep{li2026mavfusion}), history-conditioned diffusion (DRFusion~\citep{li2026drfusion}), streaming diffusion (SDMFusion~\citep{liu2026streaming}), and temporal visual-semantic fusion (TemCoCo~\citep{gong2025temcoco}). Four image fusion methods extend the comparison. MMIF-CFI~\citep{wang2026isfuse} learns stable features, EvoFuse~\citep{liu2026evofuse} targets perception, P$^2$Fusion~\citep{shi2026p2} distills thermal priors, and AWM-Fuse~\citep{li2026awm} uses text guidance.

\paragraph{Evaluation.}
SCD~\citep{aslantas2015scd}, $N_{\rm abf}$~\citep{kumar2013nabf}, and SSIM~\citep{wang2004ssim} measure complementary source content, fusion artifacts, and structural similarity, respectively. $Q_{\rm MI}$~\citep{hossny2008mi}, $Q_{\rm TE}$~\citep{cvejic2006te}, and $Q_{\rm NCIE}$~\citep{wang2005ncie} measure information transfer. MMCI~\citep{li2026ftpfusion} measures changes in modality mixing across frames, while BiSWE~\citep{zhao2025univf} measures bidirectional self-warping error. For tracking, we apply the same YOLOv7 detector~\citep{wang2023yolov7} and ByteTrack tracker~\citep{zhang2022bytetrack} to the fused videos from all methods and evaluate 12 VT-MOT sequences with TrackEval~\citep{trackeval,luiten2021hota}.

\subsection{Fusion quality and temporal consistency}
\method{} ranks first in 17 of 24 dataset--metric comparisons and in the top two throughout Table~\ref{tab:fusion-benchmarks}. It leads on SCD, SSIM, $Q_{\rm TE}$, and MMCI across all three datasets, combining source-content preservation with stable modality mixing. BiSWE decreases from the strongest baseline scores of 4.2622 to 3.8831 on M3SVD and from 5.7429 to 5.0966 on VT-MOT. On HDO, MMCI falls from 0.1146 to 0.1013.

\begin{figure}[t]
\centering
\makebox[\columnwidth]{\includegraphics[width=1.06\columnwidth]{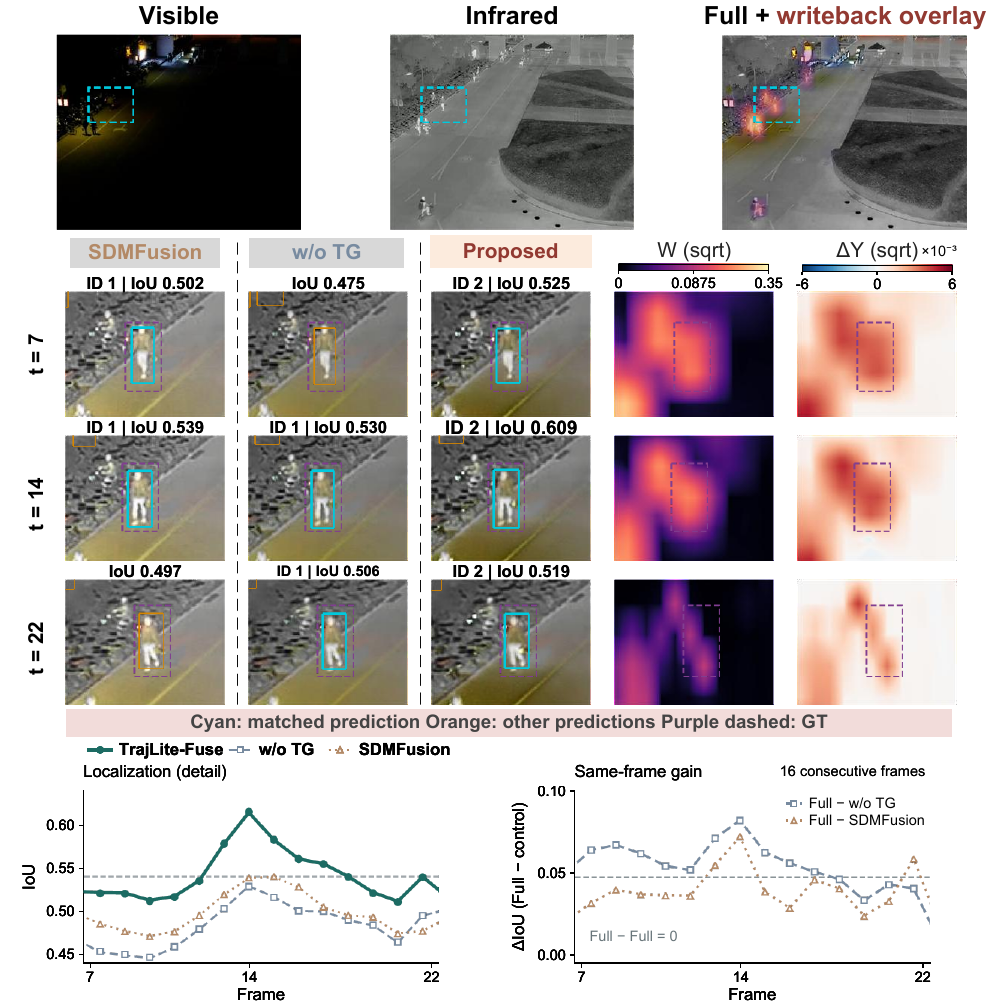}}
\caption{Target continuity over 16 low-light frames. Per-frame localization IoU (with its curve) and writeback maps compare \method{} with SDMFusion and w/o TG.}
\label{fig:target-continuity}
\end{figure}
\paragraph{Motivation validation.}
Figure~\ref{fig:target-continuity} examines one target over 16 low-light frames. The w/o TG control shares the encoder and scene base. Using same-class, one-to-one matching at IoU $\geq0.5$, \method{} matches the target in all 16 frames with a consistent predicted ID, compared with six frames each for SDMFusion and w/o TG. Its localization IoU exceeds both controls in every frame. The maps show writeback weight $W$ and output correction $\Delta Y=Y_t-Y_t^0$ around the target.

\paragraph{Tracking performance.}
Across 12 VT-MOT sequences, \method{} reaches 35.7752 HOTA and 40.8499 IDF1, exceeding the strongest respective baselines by 2.3049 and 3.1634 points (Table~\ref{tab:tracking-results}). With the detector and tracker fixed, the highest AssA (61.0845) and fewest fragments (53) show improved target association and continuity.

\subsection{Qualitative comparisons}
\begin{figure*}[!t]
\centering
\includegraphics[width=0.97\textwidth,pagebox=cropbox,clip]{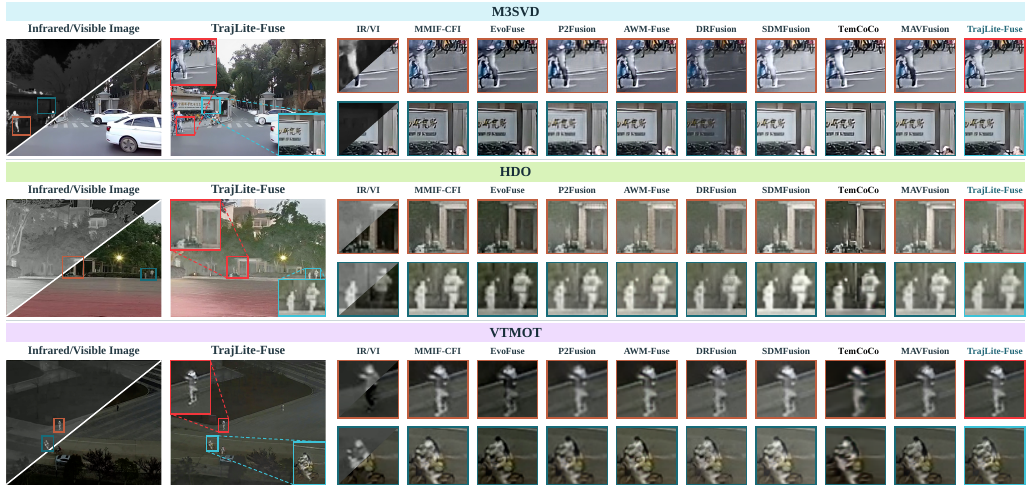}
\caption{Fusion comparisons on M3SVD, HDO, and VT-MOT. Enlarged regions show target contours and scene details.}
\label{fig:qualitative-fusion}
\end{figure*}

\begin{table*}[!t]
\centering
\captionsetup{justification=centering}
\caption{\textbf{Infrared--visible video fusion on three benchmarks.} Within each dataset, bold on pale red marks the best score and pale blue the second best. Arrows indicate the preferred direction.}
\label{tab:fusion-benchmarks}
\footnotesize
\renewcommand{\arraystretch}{0.98}
\setlength{\tabcolsep}{2pt}
\setlength{\aboverulesep}{0.30ex}
\setlength{\belowrulesep}{0.45ex}
\resizebox{\textwidth}{!}{%
\begin{tabular}{lc*{12}{c}}
\toprule
\multicolumn{1}{c}{\bfseries Method} & \multicolumn{1}{c}{\bfseries Venue} & \multicolumn{4}{c}{\bfseries HDO} & \multicolumn{4}{c}{\bfseries M3SVD} & \multicolumn{4}{c}{\bfseries VT-MOT} \\
\cmidrule(lr){3-6}\cmidrule(lr){7-10}\cmidrule(lr){11-14}
 &  & $\mathrm{SCD}\!\uparrow$ & $N_{\rm abf}\!\downarrow$ & $\mathrm{SSIM}\!\uparrow$ & $Q_{\rm MI}\!\uparrow$ & $\mathrm{SCD}\!\uparrow$ & $N_{\rm abf}\!\downarrow$ & $\mathrm{SSIM}\!\uparrow$ & $Q_{\rm MI}\!\uparrow$ & $\mathrm{SCD}\!\uparrow$ & $N_{\rm abf}\!\downarrow$ & $\mathrm{SSIM}\!\uparrow$ & $Q_{\rm MI}\!\uparrow$ \\
\midrule
MAVFusion~\citep{li2026mavfusion} & ECCV 26 & 1.3452 & 0.0264 & 0.4801 & \tabsecond{0.4779} & 1.6795 & 0.0148 & \tabsecond{0.4509} & \tabbest{0.6801} & 1.4332 & 0.0174 & 0.4324 & \tabsecond{0.5218} \\
DRFusion~\citep{li2026drfusion} & ICML 26 & 1.3900 & \tabbest{0.0081} & 0.4840 & 0.4193 & 1.5115 & \tabsecond{0.0063} & 0.3803 & 0.4135 & 1.5372 & \tabbest{0.0057} & 0.4046 & 0.4539 \\
SDMFusion~\citep{liu2026streaming} & CVPR 26 & 1.4288 & 0.0462 & 0.4900 & 0.3674 & \tabsecond{1.7384} & 0.0178 & 0.4297 & 0.4859 & 1.5253 & 0.0260 & 0.4417 & 0.4222 \\
TemCoCo~\citep{gong2025temcoco} & ICCV 25 & 1.3113 & 0.0763 & 0.3769 & 0.3989 & 1.6008 & 0.0419 & 0.3788 & 0.5576 & 1.3089 & 0.0466 & 0.3306 & 0.4341 \\
MMIF-CFI~\citep{wang2026isfuse} & CVPR 26 & 1.4501 & 0.0557 & 0.4700 & 0.3083 & 1.6907 & 0.0234 & 0.4097 & 0.3847 & 1.5114 & 0.0359 & 0.3980 & 0.3443 \\
EvoFuse~\citep{liu2026evofuse} & TPAMI 26 & \tabsecond{1.5269} & 0.0307 & 0.4707 & 0.3629 & 1.7031 & 0.0175 & 0.4212 & 0.4916 & 1.4607 & 0.0197 & 0.4286 & 0.4096 \\
P$^2$Fusion~\citep{shi2026p2} & ECCV 26 & 1.3917 & 0.0338 & 0.4534 & 0.4299 & 1.5497 & 0.0232 & 0.3788 & 0.4546 & 1.3624 & 0.0205 & 0.3979 & 0.4636 \\
AWM-Fuse~\citep{li2026awm} & TIP 26 & 1.3385 & 0.0281 & \tabsecond{0.5040} & 0.4398 & 1.6163 & 0.0212 & 0.4291 & 0.4587 & \tabsecond{1.5714} & 0.0180 & \tabsecond{0.4451} & 0.4379 \\
\midrule
\textbf{\method} & Ours & \tabbest{1.5307} & \tabsecond{0.0161} & \tabbest{0.5052} & \tabbest{0.4792} & \tabbest{1.7396} & \tabbest{0.0055} & \tabbest{0.4551} & \tabsecond{0.6470} & \tabbest{1.5779} & \tabsecond{0.0119} & \tabbest{0.4455} & \tabbest{0.5296} \\
\midrule
\multicolumn{1}{c}{\bfseries Method} & \multicolumn{1}{c}{\bfseries Venue} & \multicolumn{4}{c}{\bfseries HDO} & \multicolumn{4}{c}{\bfseries M3SVD} & \multicolumn{4}{c}{\bfseries VT-MOT} \\
\cmidrule(lr){3-6}\cmidrule(lr){7-10}\cmidrule(lr){11-14}
 &  & $Q_{\rm TE}\!\uparrow$ & $Q_{\rm NCIE}\!\uparrow$ & $\mathrm{MMCI}\!\downarrow$ & $\mathrm{BiSWE}\!\downarrow$ & $Q_{\rm TE}\!\uparrow$ & $Q_{\rm NCIE}\!\uparrow$ & $\mathrm{MMCI}\!\downarrow$ & $\mathrm{BiSWE}\!\downarrow$ & $Q_{\rm TE}\!\uparrow$ & $Q_{\rm NCIE}\!\uparrow$ & $\mathrm{MMCI}\!\downarrow$ & $\mathrm{BiSWE}\!\downarrow$ \\
\midrule
MAVFusion~\citep{li2026mavfusion} & ECCV 26 & 0.3540 & \tabbest{0.8096} & 0.1279 & 6.3763 & 0.4175 & \tabbest{0.8191} & \tabsecond{0.0916} & 4.3691 & 0.4080 & \tabbest{0.8109} & 0.1987 & 5.8403 \\
DRFusion~\citep{li2026drfusion} & ICML 26 & 0.3535 & 0.8075 & 0.2666 & 7.1486 & 0.3767 & 0.8064 & 0.2051 & 5.1091 & 0.4242 & 0.8072 & 0.2364 & 6.3193 \\
SDMFusion~\citep{liu2026streaming} & CVPR 26 & \tabsecond{0.3861} & 0.8062 & \tabsecond{0.1146} & 6.6260 & \tabsecond{0.4541} & 0.8097 & 0.1020 & 4.4603 & \tabsecond{0.4650} & 0.8072 & \tabsecond{0.1915} & \tabsecond{5.7429} \\
TemCoCo~\citep{gong2025temcoco} & ICCV 25 & 0.3308 & 0.8065 & 0.1859 & \tabbest{4.9995} & 0.3761 & 0.8127 & 0.1630 & 4.5230 & 0.4377 & 0.8074 & 0.2522 & 5.8110 \\
MMIF-CFI~\citep{wang2026isfuse} & CVPR 26 & 0.3431 & 0.8046 & 0.1704 & 7.6113 & 0.3713 & 0.8066 & 0.1508 & 5.3554 & 0.4045 & 0.8051 & 0.2695 & 6.9954 \\
EvoFuse~\citep{liu2026evofuse} & TPAMI 26 & 0.3333 & 0.8055 & 0.1685 & 6.4179 & 0.3606 & 0.8099 & 0.1204 & \tabsecond{4.2622} & 0.4191 & 0.8067 & 0.2252 & 5.8056 \\
P$^2$Fusion~\citep{shi2026p2} & ECCV 26 & 0.3484 & 0.8082 & 0.1583 & 6.3113 & 0.3787 & 0.8087 & 0.1250 & 4.4095 & 0.4006 & 0.8083 & 0.2331 & 6.1300 \\
AWM-Fuse~\citep{li2026awm} & TIP 26 & 0.3635 & 0.8083 & 0.1937 & 7.3337 & 0.3758 & 0.8092 & 0.4271 & 11.0921 & 0.3961 & 0.8075 & 0.2640 & 7.1145 \\
\midrule
\textbf{\method} & Ours & \tabbest{0.3894} & \tabsecond{0.8087} & \tabbest{0.1013} & \tabsecond{5.7747} & \tabbest{0.4566} & \tabsecond{0.8158} & \tabbest{0.0910} & \tabbest{3.8831} & \tabbest{0.4747} & \tabsecond{0.8103} & \tabbest{0.1740} & \tabbest{5.0966} \\
\bottomrule
\end{tabular}}
\end{table*}

\begin{table*}[!t]
\centering
\begin{minipage}[t]{0.395\textwidth}
\vspace{0pt}
\centering
\captionsetup{justification=centering}
\caption{\textbf{Trajectory ablations.} Scores are equal-weight means over HDO, M3SVD and VT-MOT. Colors follow Table~\ref{tab:fusion-benchmarks}.}
\label{tab:traj-ablations}
\footnotesize
\renewcommand{\arraystretch}{1.05}
\setlength{\tabcolsep}{2pt}
\setlength{\aboverulesep}{0.30ex}
\setlength{\belowrulesep}{0.45ex}
\resizebox{\linewidth}{!}{%
\begin{tabular}{lcccc}
\toprule
\multicolumn{1}{c}{\bfseries Configuration} & \multicolumn{1}{c}{\bfseries $\mathrm{SCD}\!\uparrow$} & \multicolumn{1}{c}{\bfseries $N_{\rm abf}\!\downarrow$} & \multicolumn{1}{c}{\bfseries $\mathrm{SSIM}\!\uparrow$} & \multicolumn{1}{c}{\bfseries $Q_{\rm MI}\!\uparrow$} \\
\midrule
w/o trajectory guidance & 1.4878 & 0.0131 & \tabbest{0.4736} & \tabbest{0.5565} \\
w/o local writeback & 1.5015 & 0.0138 & 0.4678 & 0.5420 \\
w/o dormant state & 1.4916 & 0.0125 & \tabsecond{0.4697} & 0.5476 \\
w/o historical identity & 1.5048 & 0.0119 & 0.4678 & 0.5475 \\
w/o normalization & \tabsecond{1.5070} & \tabsecond{0.0117} & 0.4672 & 0.5456 \\
w/o persistent tracks & 1.4845 & 0.0124 & 0.4696 & 0.5500 \\
\midrule
\textbf{\method} & \tabbest{1.6161} & \tabbest{0.0112} & 0.4686 & \tabsecond{0.5519} \\
\midrule
\multicolumn{1}{c}{\bfseries Configuration} & \multicolumn{1}{c}{\bfseries $Q_{\rm TE}\!\uparrow$} & \multicolumn{1}{c}{\bfseries $Q_{\rm NCIE}\!\uparrow$} & \multicolumn{1}{c}{\bfseries $\mathrm{MMCI}\!\downarrow$} & \multicolumn{1}{c}{\bfseries $\mathrm{BiSWE}\!\downarrow$} \\
\midrule
w/o trajectory guidance & \tabsecond{0.4169} & 0.8033 & 0.1285 & 4.9956 \\
w/o local writeback & 0.4142 & 0.8033 & 0.1274 & \tabsecond{4.9231} \\
w/o dormant state & 0.4155 & 0.8036 & 0.1272 & 4.9501 \\
w/o historical identity & 0.4161 & 0.8035 & \tabsecond{0.1266} & 4.9337 \\
w/o normalization & 0.4155 & 0.8034 & 0.1281 & 4.9244 \\
w/o persistent tracks & 0.4137 & \tabsecond{0.8037} & 0.1276 & 4.9630 \\
\midrule
\textbf{\method} & \tabbest{0.4402} & \tabbest{0.8116} & \tabbest{0.1221} & \tabbest{4.9181} \\
\bottomrule
\end{tabular}}

\end{minipage}\hfill
\begin{minipage}[t]{0.585\textwidth}
\vspace{0pt}
\centering
\captionsetup{justification=centering,skip=3pt}
\caption{\textbf{Tracking on 12 VT-MOT sequences.} YOLOv7 and ByteTrack are fixed across all fused inputs. Ranks are computed within each panel.}
\label{tab:tracking-results}
\footnotesize
\renewcommand{\arraystretch}{0.98}
\setlength{\tabcolsep}{2pt}
\setlength{\aboverulesep}{0.30ex}
\setlength{\belowrulesep}{0.45ex}
\resizebox{\linewidth}{!}{%
\begin{tabular}{@{}lcccccccc@{}}
\toprule
\multicolumn{1}{c}{\bfseries Method} & \multicolumn{1}{c}{\bfseries HOTA$\uparrow$} & \multicolumn{1}{c}{\bfseries DetA$\uparrow$} & \multicolumn{1}{c}{\bfseries AssA$\uparrow$} & \multicolumn{1}{c}{\bfseries MOTA$\uparrow$} & \multicolumn{1}{c}{\bfseries MOTP$\uparrow$} & \multicolumn{1}{c}{\bfseries IDF1$\uparrow$} & \multicolumn{1}{c}{\bfseries IDSW$\downarrow$} & \multicolumn{1}{c}{\bfseries Frag$\downarrow$} \\
\midrule
\multicolumn{9}{c}{\itshape Comparison methods} \\
\midrule
MAVFusion & 30.0083 & 18.3473 & 50.5037 & 15.3010 & 69.7622 & 33.1241 & 13 & 80 \\
DRFusion & \tabsecond{33.4703} & \tabsecond{20.6979} & 55.8847 & 16.2709 & 69.2001 & 36.6242 & 15 & 67 \\
SDMFusion & 33.3913 & 20.3178 & \tabsecond{56.4131} & \tabsecond{18.7458} & 69.3686 & \tabsecond{37.6865} & \tabbest{6} & 72 \\
TemCoCo & 29.9970 & 17.7647 & 52.1830 & 16.0870 & \tabbest{70.1616} & 33.5761 & 14 & \tabsecond{54} \\
MMIF-CFI & 30.0709 & 17.6921 & 52.5221 & 17.7258 & 68.1038 & 34.3388 & 13 & 63 \\
EvoFuse & 29.2898 & 17.2635 & 51.2929 & 12.9264 & 69.4667 & 31.5381 & 19 & 83 \\
P$^2$Fusion & 30.3371 & 18.1646 & 51.9761 & 15.2007 & 68.8412 & 33.8582 & 14 & 81 \\
AWM-Fuse & 31.5625 & 19.6563 & 52.2284 & 15.5853 & 68.3303 & 35.3331 & 13 & 80 \\
\midrule
\textbf{\method} & \tabbest{35.7752} & \tabbest{21.6620} & \tabbest{61.0845} & \tabbest{22.6087} & \tabsecond{70.1602} & \tabbest{40.8499} & \tabsecond{7} & \tabbest{53} \\
\midrule
\multicolumn{9}{c}{\itshape Trajectory ablations} \\
\midrule
w/o trajectory guidance & 35.0977 & 20.9091 & 60.6110 & 19.8161 & \tabsecond{69.8472} & 39.1018 & \tabsecond{8} & \tabsecond{57} \\
w/o local writeback & 35.2579 & 21.1741 & 60.2656 & 22.6923 & 69.6616 & 39.8706 & 11 & 61 \\
w/o dormant state & \tabsecond{35.5549} & \tabsecond{21.4065} & 61.0772 & \tabsecond{22.8595} & 69.7413 & \tabsecond{40.5311} & 9 & 61 \\
w/o historical identity & 35.3686 & 21.3768 & 60.4910 & \tabbest{23.5619} & 69.4013 & 40.4522 & 10 & 64 \\
w/o normalization & 35.5421 & 21.3199 & \tabbest{61.3629} & 21.9064 & 69.8407 & 39.9752 & 9 & 58 \\
w/o persistent tracks & 34.6863 & 20.8168 & 59.6150 & 22.0903 & 69.1566 & 39.5799 & \tabsecond{8} & 76 \\
\midrule
\textbf{\method} & \tabbest{35.7752} & \tabbest{21.6620} & \tabsecond{61.0845} & 22.6087 & \tabbest{70.1602} & \tabbest{40.8499} & \tabbest{7} & \tabbest{53} \\
\bottomrule
\end{tabular}}

\end{minipage}
\end{table*}
\paragraph{Target and scene detail.}
Figure~\ref{fig:qualitative-fusion} shows how \method{} combines target visibility with scene structure. On M3SVD, the crops retain leg contours and clothing shading alongside sign strokes and building edges. On HDO, visible human silhouettes accompany tonal detail around pillars and door frames. On VT-MOT, coherent body contours distinguish small pedestrians from the dark background.

\begin{figure}[t]
\centering
\includegraphics[width=\columnwidth]{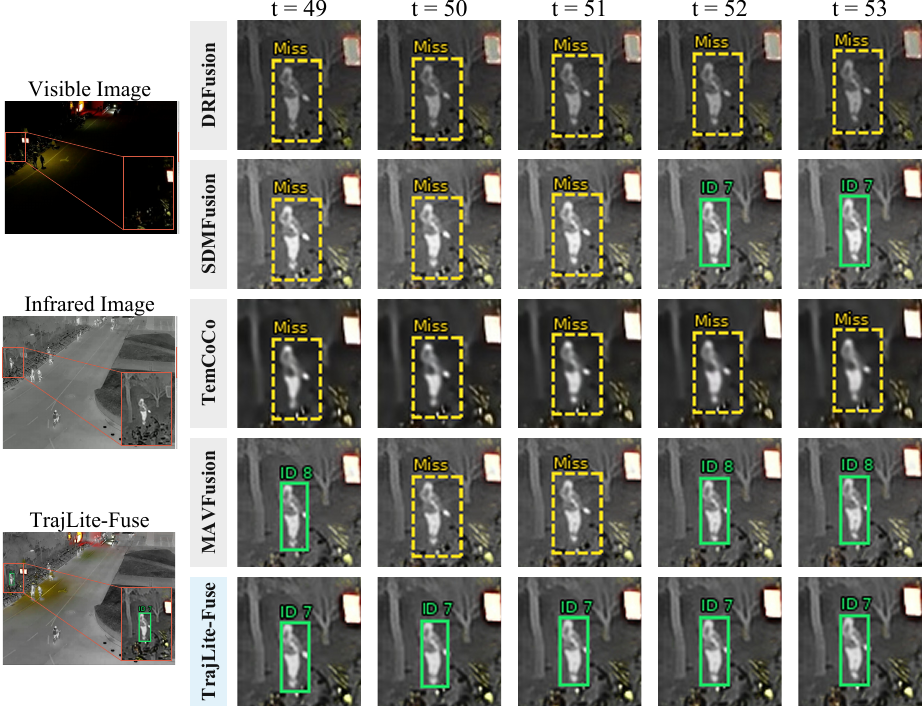}
\caption{Tracking over five consecutive frames ($t=49$--$53$, left to right). Green solid boxes show matched predictions and their identity labels; yellow dashed boxes mark unmatched targets. The left column shows the visible, infrared and fused frames at $t=49$.}
\label{fig:qualitative-tracking}
\end{figure}

\paragraph{Identity continuity.}
Figure~\ref{fig:qualitative-tracking} follows one pedestrian over $t=49$--$53$. \method{} keeps ID~7 in all five frames; SDMFusion matches the target only in the last two and MAVFusion in three, while DRFusion and TemCoCo never match it. The visible body contours support continuous localization under changing illumination, complementing the association gains in Table~\ref{tab:tracking-results}.

\subsection{Ablation studies}
\label{sec:ablations}
Table~\ref{tab:traj-ablations} gives each dataset equal weight. Table~\ref{tab:tracking-results} reports the corresponding tracking results.

\subsubsection{Trajectory guidance}
Relative to the scene base, adding trajectory guidance raises mean SCD from 1.4878 to 1.6161 and IDF1 from 39.1018 to 40.8499. These gains link source-content preservation with identity association (Fig.~\ref{fig:target-continuity}). The variant without trajectory guidance keeps eight identity switches and 57 fragments, against seven and 53 for the full model.

\subsubsection{Local writeback}
With trajectory learning retained, enabling residual writeback raises mean $Q_{\rm TE}$ from 0.4142 to 0.4402 and lowers mean $N_{\rm abf}$ from 0.0138 to 0.0112. Identity switches on the tracking subset fall from 11 to 7 and fragments from 61 to 53, while AssA rises from 60.2656 to 61.0845 and HOTA from 35.2579 to 35.7752.

\subsubsection{Dormant state and reactivation}
Dormant retention and reactivation are evaluated jointly against immediate trajectory termination. Enabling both brings Frag from 61 to 53 and identity switches from 9 to 7. Dormant slots retain identity and motion for reassociation, and the lifecycle gate activates writeback upon reactivation.

\subsubsection{Historical identity conditioning}
With the trajectory bank in place, this variant supplies the current identity candidate to the refiner. Using the persistent identity instead raises $Q_{\rm TE}$ from 0.4161 to 0.4402 and lowers MMCI from 0.1266 to 0.1221.

\subsubsection{Normalized composition}
With the same residuals, masks, and gates in the composition rule, this variant replaces normalized writeback with direct weighted addition. Normalization raises mean SCD from 1.5070 to 1.6161 and lowers $N_{\rm abf}$ from 0.0117 to 0.0112.

\subsubsection{Persistent trajectories}
Rebuilding target states in each frame preserves both local refinement and scene memory. Carrying the states across frames raises AssA from 59.6150 to 61.0845 and reduces Frag from 76 to 53.

\subsection{Efficiency}
We compare the five methods on an A800 at $640\times480$ and $1280\times720$. MAVFusion is the efficiency-oriented baseline, and \method{} is lighter still, needing 0.86M parameters against 9.15M for MAVFusion, 19.21M for TemCoCo, 112.69M for DRFusion and 839.80M for SDMFusion. It needs 26.78 and 79.98 GFLOPs per frame against 110.4 and 185.0, peaks at 0.24 and 0.69 GiB against 1.06 and 4.09 GiB, and runs at 21.81 and 5.90 FPS, second only to MAVFusion and 1.98 and 1.60 times TemCoCo.

\section{Conclusion}
\method{} uses persistent target identity to guide infrared--visible video fusion as the available cues change. Active tracks guide the corrections within the refinement budget, while dormant ones keep identity for reassociation. \method{} ranks first in 17 of 24 dataset--metric comparisons across three benchmarks. On 12 VT-MOT sequences, carrying trajectory state across frames reduces track fragmentations from 76 to 53 compared with rebuilding that state at each frame. With a fixed detector and tracker, these gains link target identity to the cues preserved by fusion.

{
    \small
    \setlength{\bibsep}{1pt}
    \bibliographystyle{ieeenat_fullname}
    \bibliography{references}
}

\end{document}